\documentclass[letterpaper, 10 pt, conference]{ieeeconf}  % Comment this line out if you need a4paper

\IEEEoverridecommandlockouts                              % This command is only needed if 
\usepackage[backend=biber,
            hyperref=true,
            url=false,
            isbn=false,
            doi=false,
            backref=false,
            style=ieee,
            citestyle=numeric-comp,
            sorting=none,%
            block=none]{biblatex}

\DeclareNameFormat{author}{%
  \nameparts{#1}%
  \usebibmacro{name:family}{\namepartfamily}{\namepartgiven}{\namepartprefix}{\namepartsuffix}%
  \usebibmacro{name:andothers}}
\DeclareNameFormat{editor}{%
  \nameparts{#1}%
  \usebibmacro{name:family}{\namepartfamily}{\namepartgiven}{\namepartprefix}{\namepartsuffix}%
  \usebibmacro{name:andothers}}

\makeatletter
\let\NAT@parse\undefined
\makeatother

\usepackage[dvipsnames,table]{xcolor}
\usepackage{graphicx}
\usepackage{caption}
\usepackage{subcaption}
\usepackage{makecell}
\usepackage{pifont}
\usepackage{multirow}
\usepackage{amsmath}
\usepackage{arydshln}
\usepackage{booktabs}
\usepackage{amsfonts}
\usepackage{float}
\usepackage[normalem]{ulem}
\usepackage{chngcntr}
\let\labelindent\relax
\usepackage[inline]{enumitem}
\usepackage{xspace}
\usepackage{wrapfig}
\usepackage{hyperref}
\usepackage{url}
\usepackage{arydshln}  % dotted table columns
\usepackage{algorithm}
\usepackage{algpseudocode}

\definecolor{burgundy}{RGB}{144,0,32}

\newif\ifclean

\newcommand{\stat}[1]{\ifclean{#1}\else {\color{Rhodamine}{#1}}\fi}

\newcommand{\method}{$\textsc{ToolCraft}$\xspace}
\newcommand{\benchmark}{$\textsc{ToolCraftBench}$\xspace}

\newcommand{\sparta}{$\textsc{SPARTA}$\xspace}

\newcommand{\custompar}[1]{
  \par
  \vspace{0.5pt}
  \noindent\textbf{#1}
}

\definecolor{LighterGray}{gray}{0.93}
\definecolor{DarkerGray}{gray}{0.73}
\newcolumntype{?}{!{\vrule width 1pt}}
\newcolumntype{g}{>{\columncolor{DarkerGray}}c}

\cleantrue  % uncomment this line for the clean version

\title{\LARGE \bf
\method: Learning State-Changing Manipulation Skills \\For Robotic Tool Use
}

\author{Priyanka Mandikal, Shivin Dass, Roberto Martín-Martín*, Kristen Grauman*% <-this % stops a space
\thanks{The University of Texas at Austin
        {\tt\small mandikal@utexas.edu}}%
\thanks{*Equal advising}% <-this % stops a space
}

\begin{document}

\maketitle
% \thispagestyle{empty}
% \pagestyle{empty}

%%%%%%%%%%%%%%%%%%%%%%%%%%%%%%%%%%%%%%%%%%%%%%%%%%%%%%%%%%%%%%%%%%%%%%%%%%%%%%%%

\begin{abstract}
    Tool use is a long-standing challenge in robotics: tasks such as slicing, peeling, and mashing require robots to repeatedly transform objects while adapting to their geometry and material properties. 
    Humans acquire such skills by observing others, reusing familiar movement patterns, and refining them through interaction. 
    Inspired by seminal work in developmental psychology on repeated motor patterns in tool use, we model these behaviors as reusable motion primitives, factorizing them into \emph{where} to act and \emph{how} to interact.
    We introduce \method{}, which extracts these primitives from long-horizon demonstrations, organizes them in a compact skill space, and learns representative skill modes. 
    At deployment, these modes support coarse-to-fine exploration 
    % for selecting and refining interactions 
    on novel objects. 
    We further introduce \benchmark{}, a physics-based simulation benchmark for repeated tool-mediated object state changes. Across simulation experiments, \method{} outperforms monolithic trajectory imitation and fixed-primitive baselines, generalizes across action locations and novel tool geometries, and adapts to unseen objects with few interactions. Real-robot experiments further demonstrate that imperfect primitives recovered from human videos can initialize the skill space and be refined through interaction.
    These results support learned, reusable tool-use primitives as a data-efficient representation for object state change tasks.
    Project page: \url{https://vision.cs.utexas.edu/projects/toolcraft} 
\end{abstract}
\section{Introduction}

Tool use is a core capability for robots operating in human environments. Everyday tasks, such as slicing, peeling, mashing, or wiping, require a robot to transform an object's state through repeated tool-object interaction.
These interactions induce \emph{object-state changes}~\cite{souvcek2022changeit,xue2023vidosc,mandikal2025spoc}, altering an object's physical form rather than merely its position or orientation.
Such tasks demand precise control of tool motion across objects with different geometries, materials, and contact responses. 
Consider slicing a carrot: the robot must position and orient the knife, establish contact, cut through the material, and withdraw before moving to the next cut. Repeating this process requires coordinating individual cutting motions as the object's geometry changes. Successful tool use therefore requires both selecting where to act and executing interactions that reliably produce the intended physical effect.

For general robot manipulation, imitation-learning methods have recently made impressive progress with expressive action-sequence models~\cite{zhao2023act,chi2023diffusionpolicy}, 
typically learned in Cartesian- or joint-space.
Many state-changing tool-use tasks, however, exhibit a particular structure: similar interaction patterns recur across locations, while their execution must adapt to object geometry and material response. 
A trajectory that cleanly slices a banana may fail on a carrot because stiffness, height, and contact response differ. 
Although joint-space actions can capture these behaviors, learning shared motion patterns alongside their variations across locations, objects and styles can require many demonstrations.
Exploring directly in raw end-effector SE(3) is inefficient because the space is high-dimensional and only a small subset of motions induce useful state change. 
This motivates a compact action representation that makes recurring interaction structure explicit while providing a structured space for physical adaptation.

\begin{figure}
    \centering
    \includegraphics[width=\linewidth]{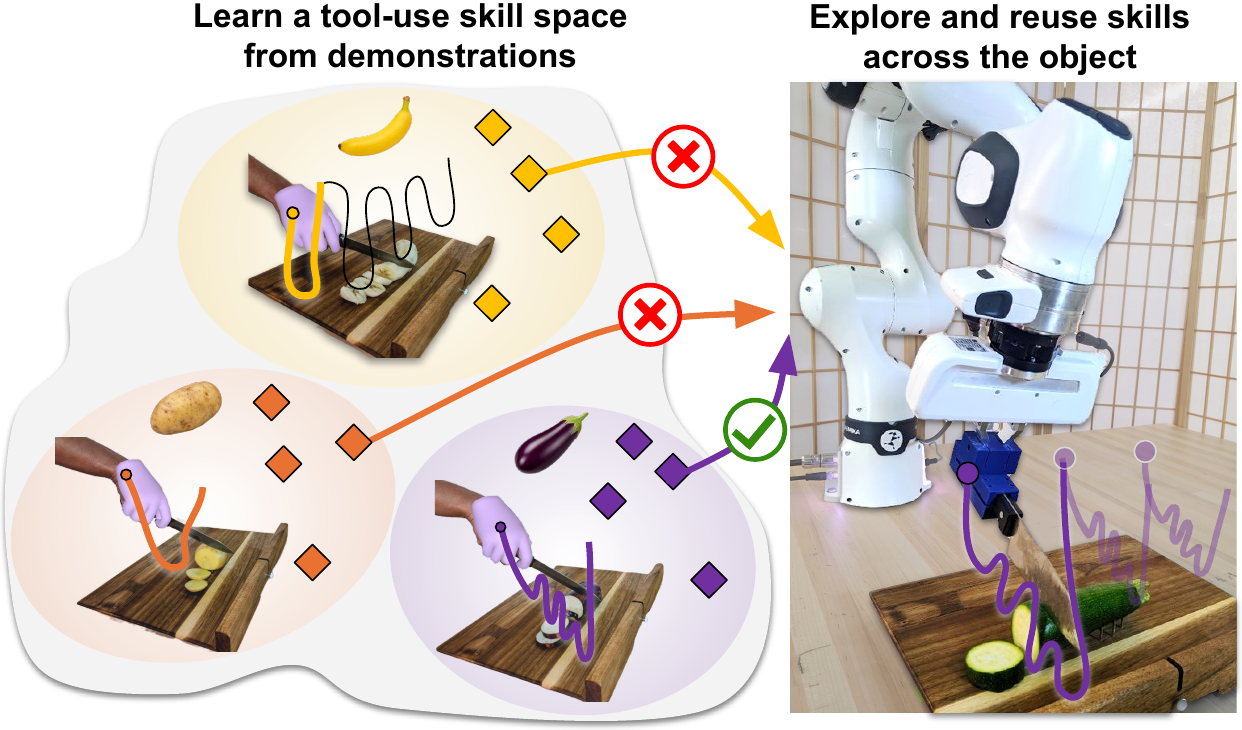}
    \caption{
    \textbf{From demonstrations to reusable tool-use skills.}
    \method extracts repeated tool–object interactions from long-horizon demonstrations and organizes them into a compact tool-use skill space.
    At deployment, representative skill modes are explored, refined, and reused across object locations on both seen and novel.
    }
    \label{fig:intro}
    \vspace{-1em}
\end{figure}

Human tool use provides some inspiration for such a representation. 
People draw on prior experience and observation, refining familiar motions through interaction with new objects. Developmental studies have similarly suggested that complex tool-use behaviors can build on repeated motor patterns refined through experience~\cite{kahrs2012role,kahrs2013motor}. Our key insight is that the repeated interactions in many state-changing tool-use tasks can be represented by reusable motion primitives: cutting strokes in slicing, pressing motions in mashing, and dragging motions in peeling. These behaviors admit a useful factorization into a \emph{spatial} component specifying \textit{where} the tool acts and a \emph{primitive} component specifying \textit{how} it interacts with the object. In slicing, for example, the spatial component selects the next cut location, while the primitive component specifies the cutting motion: a straight downward stroke may suffice for a soft banana, whereas a firmer carrot may require a sawing motion. This factorization allows repeated interaction patterns to be reused across locations and provides a compact space in which to adapt their execution.

We propose \method{}, which turns long-horizon demonstrations into a compact repertoire of reusable tool-use skills.
\method extracts repeated tool--object interactions as motion primitives, separates \emph{where} to act from \emph{how} to interact, and embeds the latter in a learned skill manifold.
A factorized visual policy predicts the spatial target from the full scene and the interaction skill from an object-centric observation, allowing learned primitives to be reused across locations.
Crucially, \method learns representative skill modes from the primitive manifold in an unsupervised manner.
At deployment, these modes guide coarse-to-fine exploration: the robot first probes qualitatively different skills, then refines locally around promising ones.
This structured search enables adaptation to new objects with only a handful of physical interactions (see Fig.~\ref{fig:intro}).

We evaluate \method{} in simulation and on a real robot across three tool-use tasks: mashing, slicing, and peeling. To support controlled evaluation, we introduce \benchmark{}, a physics-based simulation benchmark for repeated tool-mediated object transformations. Our experiments examine learning from limited demonstrations, generalization to new action locations, zero-shot transfer to novel tool geometries, and adaptation to unseen objects. Across the evaluated settings, \method{} outperforms monolithic trajectory imitation and fixed-primitive baselines, while exploration in the learned skill space enables adaptation to novel objects with a small number of interactions. Real-robot experiments further show that the skill space can be constructed from imperfect primitives recovered from human videos and refined through interaction. These results support spatial–primitive factorization as a data-efficient action representation for repeated, state-changing tool use.

\section{Related Work}
\label{sec:related_work}

\custompar{Robotic tool use.}
Robot tool use is challenging because the robot must reason jointly about object geometry, tool geometry, and interaction forces~\cite{qin2023robottooluse}. 
Prior work has addressed several components of this problem, including tool affordance reasoning~\cite{stoytchev2005behavior,jain2011toolaffordance,mar2017toolaffordance,mandikal2021graff}, tool selection~\cite{tee2022toolcognition,saito2021selecttools}, tool grasping~\cite{fang2020taskoriented,hoffmann2014adaptive,mandikal2021dexvip}, and contact-rich tool--environment control~\cite{suomalainen2022survey,vandermerwe2023complianttool,liang2023hfvc}. 
Other works study individual state-changing tasks such as slicing~\cite{heiden2021disect,xu2023roboninja,beltran2024sliceit,mandikal2025sparta}, peeling~\cite{ye2024morpheus,chen2024vegetablepeeling,lin2026peel}, and mashing~\cite{mandikal2025sparta}. 
Closest to our setting, \sparta~\cite{mandikal2025sparta} proposes a unified visual-progress representation for a family of object state-change tasks, but its action space remains largely prescribed: the policy predicts a 2D location for tool application, while the motion itself is a manually scripted primitive for each task, object, and tool. 
\method addresses this bottleneck by discovering tool-use primitives directly from teleoperated or human demonstrations, replacing hand-engineered motions with a compact, factorized skill space.

\custompar{Visuomotor imitation from demonstrations.}
Modern imitation learning has made rapid progress by training expressive visuomotor policies~\cite{zhao2023act,chi2023diffusionpolicy} on large-scale robot datasets~\cite{open_x_embodiment_rt_x_2023,khazatsky2024droid}, while human videos provide an increasingly scalable source of supervision for cross-embodiment robot learning~\cite{ren2025motiontracks,lepert2025phantom,chen2025toolinterface,tang2025mimicfunc}. 
These methods demonstrate the power of demonstrations, but typically use them to train policies over full action sequences. 
For long-horizon tool use, such monolithic action representations can be brittle: interaction errors compound over repeated contact, while trajectories that succeed on one object may fail on another with different geometry or material response.
\method instead uses demonstrations as the raw material for discovering a factorized primitive skill space, 
enabling efficient robot-side adaptation through latent exploration.

\custompar{Skill abstractions and latent action spaces.}
A key strategy for making long-horizon robot learning tractable is to replace low-level control with temporally extended skills. 
Classical movement primitives, such as DMPs~\cite{ijspeert2013dmp,saveriano2023dmp} and ProMPs~\cite{paraschos2013promp}, provide compact trajectory families that can be retargeted, conditioned, or adapted.
Recent methods learn latent skills from demonstrations, offline data, or simulation for planning and reinforcement learning~\cite{pertsch2020spirl,allshire2021laser,rana2023residualskill,hu2025slac}, while others use predefined behavior primitives~\cite{nasiriany2022maple}, structured priors~\cite{bahety2024screwmimic} or exploit periodic demonstrations to learn rhythmic controllers~\cite{yang2022periodic}. 
These works show that action space design is critical for sample-efficient learning and exploration, but skill abstractions are typically predefined, learned from broad offline experience, or optimized for individual tasks.
\method instead discovers a compact skill space directly from few tool-use demonstrations, factorizing each motion segment into a spatial factor---where the tool acts---and a primitive factor---how it moves. 
This makes tool skills compositional across locations, objects, and tool instances.

\custompar{Benchmarks and simulators for manipulation.}
Simulation benchmarks have been central to progress in robot learning, providing rich environments for an array of household robotics tasks~\cite{zhu2020robosuite,xiang2020sapien,gu2023maniskill2,mees2022calvin,liu2023libero,nasiriany2024robocasa,li2023behavior, balaji2026oopsieverse}.
Yet these suites largely focus on rigid-body manipulation, articulated-object interaction, rearrangement, or task composition, rather than repeated tool contact that progressively transforms object state. 
RoboToolBench~\cite{gao2026vlmgineer} evaluates VLM-guided tool design, but focuses on inventing tools for rigid-body tasks. DiSECt~\cite{heiden2021disect} provides a differentiable simulator for cutting, but is specialized to a single transformation. 
\benchmark fills this gap with a physics-based benchmark suite for repeated tool-mediated transformations, modeling mashing, slicing, and peeling through contact-gated state changes. 
To our knowledge, it is the first robotics benchmark for systematic evaluation across multiple state-changing deformable tool-use tasks.

\section{ToolCraft: Factorized Tool-Use Skill Learning}
\label{sec:approach}

\begin{figure*}[t]
    \centering
    \includegraphics[width=\linewidth]{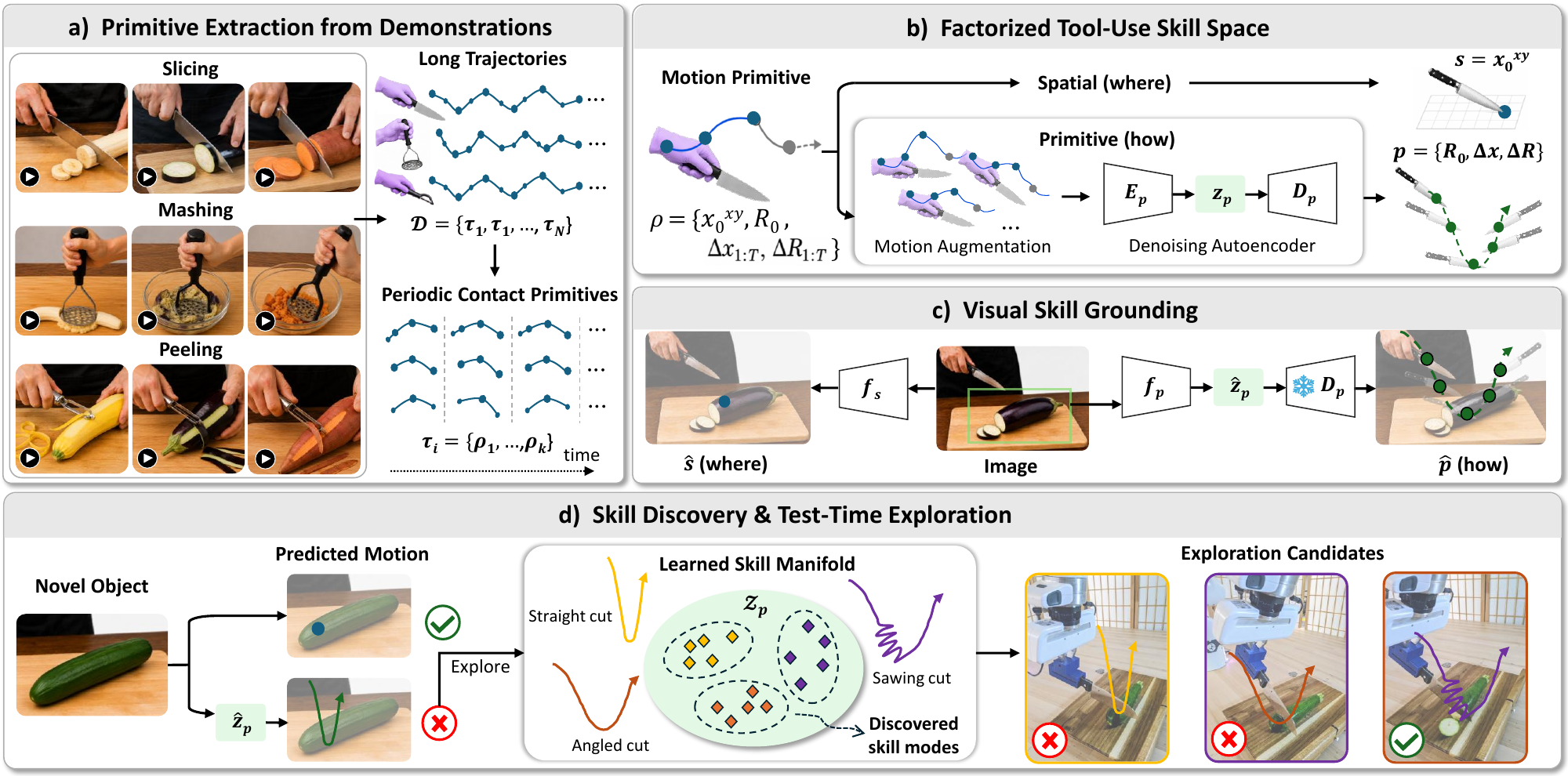}
    \caption{
\textbf{ Overview of \method.}
\textbf{a)} We decompose long-horizon demonstrations into periodic contact primitives that capture reusable tool--object interactions.
\textbf{b)} Each primitive is factorized into a spatial component---\textit{where} to act---and a learned primitive manifold---\textit{how} to interact; smooth motion augmentation enriches this manifold from sparse demonstrations.
\textbf{c)} Visual grounding predicts the spatial target from the full scene and the primitive latent from an object-centric crop.
\textbf{d)} At test time, \method enables sample-efficient exploration in the learned latent space: unsupervised skill modes provide executable anchors for coarse-to-fine refinement, recovering effective interaction strategies with only a few physical trials.
}
    \label{fig:overview}
\vspace{-1em}
\end{figure*}

\method learns a compact, reusable skill space for tool use from only a handful of demonstrations. We represent long-horizon demonstrations as repeated motion segments, each factorized into a \emph{spatial factor}---where the tool acts---and a \emph{primitive factor}---how it moves (Sec.~\ref{sec:primitive_representation}). We then learn a factorized skill manifold from these motion primitives (Sec.~\ref{sec:skill_manifold}) and ground it in visual observations for skill selection (Sec.~\ref{sec:visual_grounding}). The resulting low-dimensional skill space supports efficient adaptation to novel objects across tasks (Sec.~\ref{sec:latent_exploration}).

\subsection{Tool-Use Primitive Representation}
\label{sec:primitive_representation}

Let $\mathcal{D}=\{\tau_i\}_{i=1}^{N}$ denote a set of long-horizon tool-use demonstrations as shown in Fig.~\ref{fig:overview}-a. We decompose each trajectory into a sequence of repeated \emph{contact primitives},
\begin{equation}
    \tau_i = \{\rho_i^0,\ldots,\rho_i^{k_i}\},
\end{equation}
where each primitive begins when tool--object contact is established and ends when contact is released.
For human demonstrations, we detect contact with HOI-DETR~\cite{darkhalil12026hoidetr}, identify repeated contact cycles, and recover the corresponding 3D wrist trajectories using HaMeR~\cite{pavlakos2024hamer}. By focusing on contact-rich motion, the learned skill representation captures motion that directly drives object state change.

For a primitive of length $T$, we represent wrist motion as
\begin{equation}
    \rho =
    \left\{
        \mathbf{x}_{0}^{xy},
        \mathbf{R}_{0},
        \Delta\mathbf{x}_{1:T},
        \Delta\mathbf{R}_{1:T}
    \right\},
\end{equation}
where $\mathbf{x}_{0}^{xy}\in\mathbb{R}^2$ is the planar application location, $\mathbf{R}_{0}$ is the orientation at first contact, and $\Delta\mathbf{x}_{1:T}\in\mathbb{R}^3$ and $\Delta\mathbf{R}_{1:T}$ describe the subsequent relative motion. We factorize
\begin{equation}
    \rho = (s,p), \quad
    s = \mathbf{x}_{0}^{xy}, \quad
    p =
    \left\{
        \mathbf{R}_{0},
        \Delta\mathbf{x}_{1:T},
        \Delta\mathbf{R}_{1:T},
        T
    \right\},
    \label{eq:factorization}
\end{equation}
where $s$ specifies \textit{where} the tool acts and $p$ specifies \textit{how} it moves (Fig.~\ref{fig:overview}-b). Removing absolute position from $p$ makes primitive motion reusable across workspace locations. 
For learning, the motion deltas are encoded as a fixed $64\times6$ sequence while preserving relative duration: shorter primitives occupy a proportional prefix and are zero-padded thereafter.
At execution, the robot moves above the predicted target $s$ with orientation $\mathbf{R}_0$, descends from a fixed height until contact is detected, executes the predicted primitive, and retracts. The vertical contact position is therefore resolved online rather than predicted, improving robustness to variation in object and tool geometry.

\subsection{Learning the Primitive Skill Manifold}
\label{sec:skill_manifold}

The primitive factor $p$ is high-dimensional but only sparsely observed from a handful of demonstrations.
To build a richer and more searchable skill space, we expand each demonstrated primitive into a local family of plausible interaction variants.
For each primitive, we generate smooth variants by perturbing translation, rotation, timing, and duration.
For human-video primitives, we additionally vary motion depth along the tool-object contact normal, generating stronger and weaker contact variants that are not recoverable from vision alone.
We then learn a primitive manifold $\mathcal{Z}_p$ using a denoising autoencoder~\cite{icml2008denoisingae} (Fig.~\ref{fig:overview}-b).
Given an augmented primitive $p$, the encoder receives a lightly corrupted version $\tilde p$ and reconstructs the clean motion,
\begin{equation}
    z_p = E_p(\tilde p), \qquad
    \hat p = D_p(z_p).
\end{equation}
During training, we optimize a reconstruction loss $\mathcal{L}_{\mathrm{rec}}$ over the primitive representation.
Together, structured augmentation and denoising turn sparse demonstrations into a richer, locally smooth, and searchable manifold of tool-use skills.
The learned decoder $D_p$ is then frozen, with $\mathcal{Z}_p$ serving as the action space for visual grounding and latent exploration.

\subsection{Visual Skill Grounding}
\label{sec:visual_grounding}

Having learned a compact primitive manifold, we next ground the factorized action representation in perception (Fig.~\ref{fig:overview}-c). A position predictor $f_s$ maps scene images $I_s$ to the location of interaction,
$\hat{s}=f_s(I_s)$ and
an object-centric predictor $f_p$ maps the object crop $I_p$ to the primitive latent,
$\hat{z}_p=f_p(I_p)$,
which is decoded into interaction motion by the trained decoder from Section~\ref{sec:skill_manifold},
$\hat{p}=D_p(\hat{z}_p)$.
The predictors are supervised with 
spatial targets $s$ and primitive codes $z_p=E_p(p)$ extracted from the provided demonstrations.
At execution, $(\hat{s},\hat{p})$ are composed using the contact procedure in Sec.~\ref{sec:primitive_representation}, with perception refreshed before each successive primitive.
This perceptual factorization mirrors the action structure: the full scene provides the spatial context to determine \textit{where} to act, while the object crop emphasizes the geometry and appearance relevant to deciding \textit{how} to act.

\subsection{Skill Learning and Online Exploration}
\label{sec:latent_exploration}

A key benefit of the learned primitive manifold $\mathcal{Z}_p$ is that it organizes plausible tool-use motions into a compact, structured skill space. This structure becomes especially valuable when the initial prediction does not succeed at deployment: 
novel objects may require different interactions due to unknown material properties, while human-video demonstrations additionally inherit pose-estimation and embodiment errors. 
Rather than search over free-form robot trajectories, \method probes meaningful variations already captured by the learned manifold. 
We exploit $\mathcal{Z}_p$ in two steps (Fig.~\ref{fig:overview}-d): first, we learn representative skill modes offline; then, we use these modes to guide efficient exploration when execution requires refinement.

\custompar{Unsupervised skill clustering.}
We first organize the learned primitive manifold $\mathcal{Z}_p$ into a compact set of representative skill modes.
Each demonstrated primitive is encoded as $z_{p,i}=E_p(p_i)$.
Rather than using Euclidean distance, which may connect motions across unsupported regions of the latent space, we construct a local neighborhood graph and measure geodesic distance along the demonstrated manifold.
We then apply $k$-medoids under this distance to obtain a skill library $\mathcal{M}=\{m_1,\ldots,m_K\}$.
Because each medoid corresponds to an observed primitive rather than an averaged latent, every learnt mode is directly decodable and executable.
Clustering is fully unsupervised: object identity, primitive labels, and test outcomes are never used.
The resulting modes serve as anchors for test-time exploration.

\custompar{Test-time exploration over learnt skills.}
At deployment, \method uses the learnt skill modes as anchors for efficient search within $\mathcal{Z}_p$. For each interaction, the visual policy predicts a spatial target $\hat{s}_t$ and an initial primitive latent $\hat{z}_{p,t}$. During exploration, $\hat{s}_t$ remains fixed while only $z_p$ varies, isolating adaptation to \textit{how} the tool interacts. If the initial primitive is unsuccessful, we probe medoids $m\in\mathcal{M}$ before refining locally around the most promising candidate. 
This coarse-to-fine strategy first explores qualitatively different tool motions, then spends additional trials on fine variations within a promising mode.

Each candidate $c$ is scored by quality-adjusted progress,
\begin{equation}
    \Delta Q(c)=Q(o_{t+1}^{c})-Q(o_t),
    \label{eq:Q}
\end{equation}
where $Q$ captures transformation quality (e.g., area mashed or peeled), while  penalizing unsafe or damaging candidates.
Algorithm~\ref{alg:latent_exploration} summarizes the search. \Call{Evaluate}{} executes $D_p(z_p)$ at fixed $\hat{s}_t$, while \Call{Best}{} selects the highest-quality valid candidate among those evaluated within budget $B$.

For irreversible real-world transformations, candidate skills are evaluated on matched fresh instances or untouched regions during a short calibration phase; successful latents are then prioritized at subsequent interaction locations as the spatial target is recomputed. 
This is a key advantage of \method: only a handful of physical trials are sufficient to identify an effective tool-use strategy that can be reused throughout the long-horizon task.

\begin{algorithm}[t]
\caption{\method Latent Skill-Space Exploration}
\label{alg:latent_exploration}
\begin{algorithmic}[1]
\Require observation $o_t$, latent cluster medoids $\mathcal{M}$, validated skill history $\mathcal{H}$, budget $B$

\State $\hat{s}_t,\hat{z}_{p,t} \gets \Call{Predict}{o_t}$
\State $\mathcal{E} \gets
\begin{cases}
\operatorname{rank}(\mathcal{H}), & \mathcal{H}\neq\emptyset,\\
[\hat{z}_{p,t}], & \text{otherwise}
\end{cases}$
\State $\mathcal{E} \gets \mathcal{E}\Vert\mathcal{M}$

\For{$z_p \in \mathcal{E}$ \textbf{while} trials $<B$}
    \State $(\Delta Q,\Delta d,v)_{z_p}
    \gets \Call{Evaluate}{o_t,\hat{s}_t,z_p}$
\EndFor

\State $\mathcal{N}\gets\emptyset$
\If{no skill succeeds and trials $<B$}
    \State $z_p^\dagger \gets \Call{Best}{\mathcal{E}}$
    \State $\mathcal{N} \gets \operatorname{NN}_{\mathcal{Z}_p}(z_p^\dagger)$
    \For{$z_p \in \mathcal{N}$ \textbf{while} trials $<B$}
        \State $(\Delta Q,\Delta d,v)_{z_p}
        \gets \Call{Evaluate}{o_t,\hat{s}_t,z_p}$
    \EndFor
\EndIf

\State $z_p^\star \gets \Call{Best}{\mathcal{E}\cup\mathcal{N}}$
\State $\mathcal{H} \gets \Call{Update}{\mathcal{H},z_p^\star}$
\State \Return $z_p^\star$
\end{algorithmic}
\end{algorithm}

\section{ToolCraftBench: A Simulation Benchmark for State-Changing Tool Use}
\label{sec:benchmark}

\begin{figure*}[t]
    \centering
    \includegraphics[width=\linewidth]{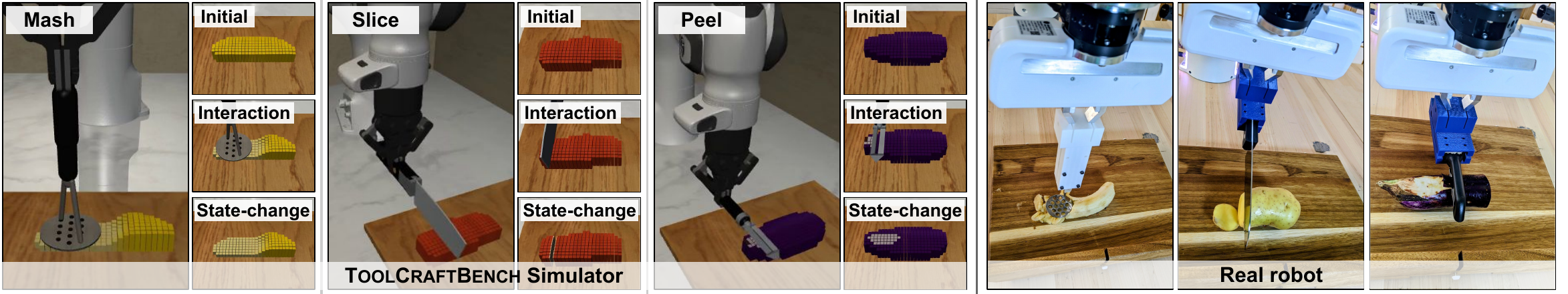}
    \caption{
    \textbf{\benchmark} captures persistent, contact-driven object state change across three tool-use tasks. Each panel shows the object before, during, and after interaction: Mash induces graded deformation, Slice forms separating kerfs, and Peel removes the surface layer. 
    Persistent state changes make progress cumulative and  interactions history-dependent.
    }
    \label{fig:benchmark_rollouts}
    \vspace{-1em}
\end{figure*}

Real-world trial-and-error is particularly costly for state-changing tool-use tasks: interactions may involve sharp tools, irreversible object changes, difficult resets, and perishable materials. A simulation testbed that captures the task-relevant effects of contact therefore provides a practical setting for rapidly developing and evaluating tool-use strategies before before committing to expensive or unsafe real-world trials.

We introduce \benchmark, a physics-based simulation benchmark for repeated, contact-rich tool use. Unlike existing manipulation suites centered on rigid-body motion or articulated-object interaction \cite{zhu2020robosuite, xiang2020sapien, gu2023maniskill2, mees2022calvin, liu2023libero, nasiriany2024robocasa, li2023behavior}, \benchmark focuses on tasks in which repeated tool contact progressively transforms object state. The benchmark comprises three complementary tasks---mashing, slicing, and peeling---spanning bulk deformation, material separation, and surface-layer removal (Fig.~\ref{fig:benchmark_rollouts}). All tasks share the same Franka Panda workspace and perception and control interfaces, enabling systematic evaluation across distinct state-changing behaviors.

\subsection{Benchmark Design: Persistent Contact-Driven Dynamics}
\label{sec:benchmark_design}

The central design goal of \benchmark is to ensure that arbitrary 6-DoF tool motions produce meaningful physical consequences. The robot controls the tool freely, while object transformation is determined by the resulting contact, force, and motion. We couple MuJoCo~\cite{todorov2012mujoco} contact dynamics with task-specific material-state models that convert these interactions into persistent object state changes.

Each object is represented by a persistent 2.5-D grid of material states. For task $q$, the object evolves according to
\begin{equation}
    \chi_{t+1}
    =
    G_q\!\left(
        \chi_t,\mathcal{C}_t,F_t,\Delta x_t;\theta_o
    \right),
\end{equation}
where $\chi_t$ denotes the current object state, $\mathcal{C}_t$ identifies the tool-contacted grid cells, and $F_t$ contains the corresponding normal and tangential contact forces. $\Delta x_t$ denotes the realized translational and rotational tool displacement; together with $F_t$, it determines interaction quantities such as impulse and work. Finally, $\theta_o$ specifies the object's geometry and material-dependent yield, erosion, and damage thresholds.

The benchmark makes four deliberate design choices. First, transformations are \emph{interaction-driven}: progress depends on contact, force, and tool motion, so trajectories are evaluated by the physical effects they induce. Second, transformations are \emph{persistent}: deformation, cuts, peeled regions, and damage accumulate over time, so each primitive acts on the state produced by previous interactions. Third, responses are \emph{material-dependent}: the same motion can produce different outcomes on objects with different resistance, making primitive choice consequential. Finally, we factor out object stabilization to isolate tool-mediated transformation from rigid-body motion: the object remains fixed on the board while its internal material state evolves, analogous to stabilization by a second hand or fixture in real tool use.

Rather than reproduce full continuum mechanics, \benchmark models the task-relevant material dynamics needed to distinguish effective, ineffective, and damaging interactions. The 2.5-D grid provides a tractable discrete approximation of object geometry, while material parameters capture resistance to normal, tangential, torsional, and frictional loading. This abstraction yields graded, history-dependent outcomes: effective motions drive transformation, excessive interaction causes irreversible quality loss, and inappropriate motions can fail despite establishing contact. The result is a controlled and computationally efficient testbed in which tool-use strategies are distinguished by the physical effects they produce.

\subsection{State-Changing Tool-Use Tasks}
\label{sec:benchmark_tasks}

Each task instantiates the transition model $G_q$ with a different persistent material state and interaction mechanism with a task-appropriate rigidly held tool such as a masher, knife, or peeler (see Fig.~\ref{fig:benchmark_rollouts}). 
The models are designed so that successful transformation depends not merely on making contact, but on applying the appropriate combination of force and motion for the object at hand.

\custompar{Mashing.}
The object is modeled as a spatial height field with persistent deformation and damage. Normal loading compresses the object, while harder materials additionally require tangential or torsional work to yield effectively. 
Thus, a simple press may suffice for a soft object, whereas harder objects benefit from richer motions such as rocking or twisting. 
Excessive interaction after deformation accumulates irreversible damage, distinguishing effective mashing from indiscriminate force application.

\custompar{Slicing.}
Progressive material separation is modeled along the observed blade path. Blade--object contact accumulates a material-dependent cutting dose from normal loading and tangential blade motion; once sufficient progress spans the object cross-section, the resulting kerf persists as a separating seam. 
Harder materials therefore favor motions that generate sustained cutting work, such as sawing, while incomplete or excessive interaction leads to partial cuts or quality loss.

\custompar{Peeling.}
Peeling models progressive surface-layer removal under constrained blade contact. Progress occurs only when the tool maintains appropriate contact and tangential motion, causing connected regions of the outer layer to be removed along the tool path. Excessive loading causes persistent gouging and alters subsequent interaction, making successful peeling depend on both coverage and retained object quality.

\section{Experimental Evaluation}
\label{sec:expts}

\custompar{Setup.}
All tasks share a Franka Panda workspace, a physical cutting board, rigidly-mounted task-specific tools, board-relative cameras, and an operational-space controller~\cite{luo2024serl} for compliant interaction. 
To match the benchmark assumption, real objects are secured using a spiked cutting board, allowing us to isolate tool--object interaction without requiring a second arm for stabilization. 
Policies observe both a full-scene RGB image and an object-centric crop.

\custompar{Demonstrations.}
Simulation experiments use expert robot demonstrations to isolate action representation and generalization from human demonstration noise. For each source object, demonstrations cover three of five board-relative regions, with the remaining object--region pairs held out for spatial generalization. Real-robot experiments instead use human-video primitives, which inherit pose-estimation, calibration, and embodiment errors; we therefore fix object location and focus on whether latent refinement can recover successful tool--object interaction.

\custompar{Objects.}
Each task uses \stat{three} source objects---banana, eggplant, and sweet potato---spanning increasingly resistant material responses, together with \stat{five} held-out objects covering a broader range of material properties. 
Policies receive neither object identity nor privileged material parameters.

\custompar{Tools.}
Each task uses a canonical masher, knife, or peeler. To evaluate zero-shot tool transfer, we construct geometry variants that modify task-relevant dimensions and morphology while keeping the learned policy fixed. Tool identity and geometry are not provided to the policy.

\custompar{Metrics.}
Our primary metric is \emph{quality-adjusted task progress} $Q\in[0,100]\%$ (Eq.~\ref{eq:Q}), which measures task completion (e.g., area mashed or peeled, cut depth) while penalizing task-specific degradation (e.g., over-mashed, gouged, or excessive board contact areas discounted). 
Sample efficiency during exploration is measured by the number of physically executed primitive candidates over the full long-horizon task.

\custompar{Comparison.}
We compare against complementary approaches chosen to isolate the role of the action representation.
(1) \textit{Vanilla BC} directly predicts actions every timestep, testing whether monolithic behavioral cloning is sufficient.
(2) \textit{ACT-CVAE} is a temporally chunked conditional-VAE policy inspired by ACT~\cite{zhao2023act}, testing whether temporal abstraction alone resolves the challenge; we use this variant as the Transformer-based ACT performed poorly in our setting.
(3) \textit{SPARTA}~\cite{mandikal2025sparta} predicts only where to act in 2D, testing whether spatial prediction alone with a fixed scripted primitive suffices.
\method instead learns a spatial action together with a learned primitive skill manifold.
Finally, in simulation, \textit{Oracle} reruns the task expert in each evaluation condition and provides an upper-reference performance.
All learned methods use identical demonstrations, observations, action limits, and evaluation conditions.

\subsection*{Experiments and Results:}

\begin{figure}[t]
    \centering
    \includegraphics[width=\linewidth]{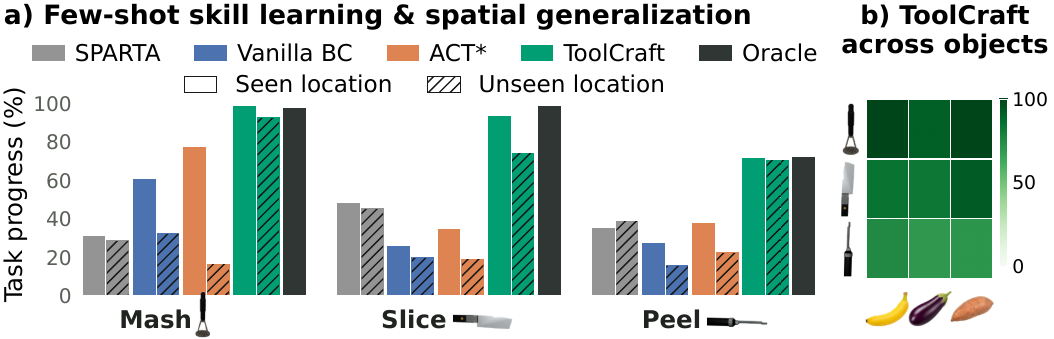}
    \caption{
    Few-shot skill learning in \benchmark.
    \textbf{a)} \method substantially outperforms monolithic BC and fixed-primitive baselines on seen and held-out object--location pairs, while \textbf{b)} maintaining strong progress across source objects.
    }
    \label{fig:seen_unseen_results}
\vspace{-1em}
\end{figure}

\custompar{Q1) Does \method enable few-shot skill learning and spatial generalization?}
\label{sec:seen_results}
We first isolate the value of the action representation without test-time exploration.
We evaluate on seen and held-out object--location combinations, testing whether learned tool motions can be reused independently of where they are applied.
As shown in Fig.~\ref{fig:seen_unseen_results}-a, \method outperforms all baselines across all three tasks, approaching Oracle performance with little degradation under spatial shift.
Monolithic BC can make progress on forgiving interactions such as mashing with a wide plate, but struggles on precision tasks like slicing and peeling, where small trajectory errors disrupt contact and compound over time; temporally consistent and distributionally robust ACT does not resolve this limitation.
SPARTA exhibits the complementary failure mode: predicting only \textit{where} is insufficient when \textit{how} is fixed, as its lowest-effort primitive fails when interaction demands increase.
By independently grounding the spatial target and selecting an object-appropriate primitive from the learned skill manifold, \method maintains high progress across diverse objects (Fig.~\ref{fig:seen_unseen_results}-b).
These results show that factorizing \textit{where} and \textit{how} yields a more robust and spatially compositional representation for long-horizon tool use.

\begin{figure}[t]
    \centering
    \includegraphics[width=\linewidth]{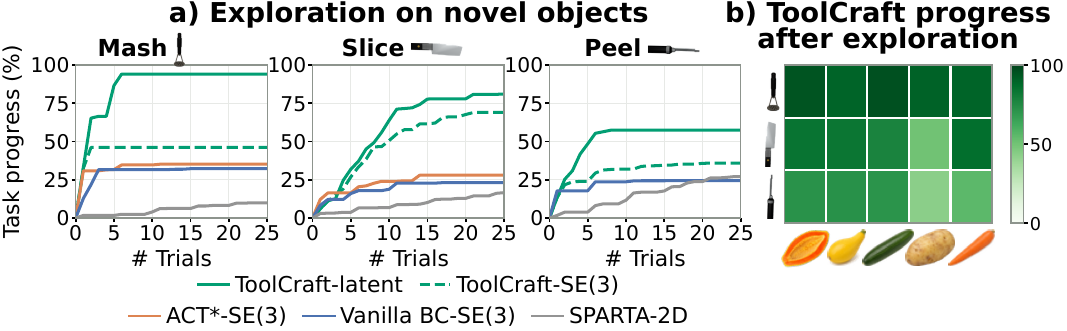}
    \vspace{-1.5em}
    \caption{
    Novel-object exploration in \benchmark.
    \textbf{a)} \method's cluster-guided latent search discovers effective primitives substantially faster than raw-trajectory, behavior-cloning, and spatial-search baselines.
    \textbf{b)} The resulting skills achieve strong progress across held-out objects with diverse geometries and material properties.
    }
    \label{fig:novel_object_exploration}
    \vspace{-1em}
\end{figure}

\vspace{2mm}
\custompar{Q2) Can \method adapt efficiently to novel objects?}
We evaluate five held-out objects in simulation and ask how efficiently different action spaces discover effective interaction strategies under the same physical trial budget. Fig.~\ref{fig:novel_object_exploration}-a reports the best task progress discovered as candidate interactions accumulate. 
\method's cluster-guided latent search improves rapidly across all three tasks, reaching high progress with far fewer trials than the baselines.
The contrast reveals why the action space matters. 
BC and ACT explores perturbations of raw $SE(3)$ trajectories, a vast space dominated by ineffective motions, while SPARTA can vary only \textit{where} a fixed primitive is applied and therefore cannot correct a mismatch in interaction strength or style. 
\method instead searches structured variations of \textit{how} to interact, enabling it to adapt primitive motion to the object. Fig.~\ref{fig:novel_object_exploration}-b shows that these gains persist across held-out objects with diverse geometries and material responses, demonstrating that sparse demonstrations can yield effective object-specific strategies with only a small number of physical trials.

\begin{figure}[t]
    \centering
    \includegraphics[width=0.9\columnwidth]{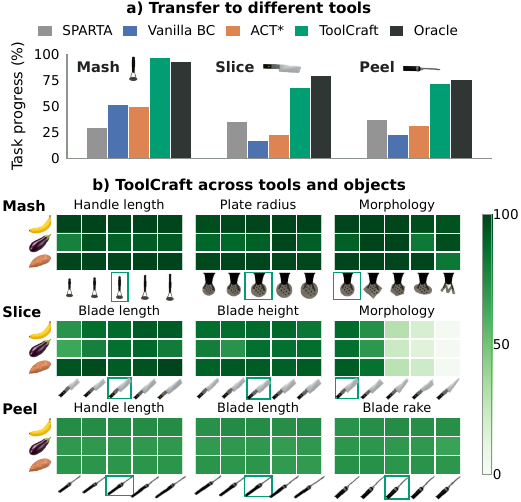}
    \caption{
    Zero-shot tool transfer in \benchmark.
    \textbf{a)} \method substantially outperforms the baselines on unseen tool geometries averaged across objects. 
    \textbf{b)} Performance is robust across changes in tool size, shape, and morphology; green outlines mark the canonical training geometry.
    }
    \label{fig:tool_transfer}
    \vspace{-1em}
\end{figure}

\vspace{2mm}
\custompar{Q3) Do learned skills transfer zero-shot across tool geometries?}
We freeze all policies and evaluate unseen tool variants without providing tool identity, geometry, or additional demonstrations. As shown in Fig.~\ref{fig:tool_transfer}-a, \method substantially outperforms the baselines, approaching Oracle performance on Mashing and remaining strong on Slicing and Peeling. Free-form BC policies are tightly coupled to the demonstrated tool geometry and degrade sharply as contact geometry changes. Both \method and \sparta are more robust because contact is established before interaction; however, \sparta remains limited by a fixed primitive, whereas \method selects an object-appropriate motion from its learned skill manifold. 
Fig.~\ref{fig:tool_transfer}-b shows strong transfer across changes in tool dimensions and morphology, demonstrating that learned primitives can be reused across substantially different physical tools without retraining. 
Slicing is the most sensitive to morphology, with performance dropping as blade shape diverges from the training geometry.

\begin{figure}[t]
    \centering
    \includegraphics[width=\linewidth]{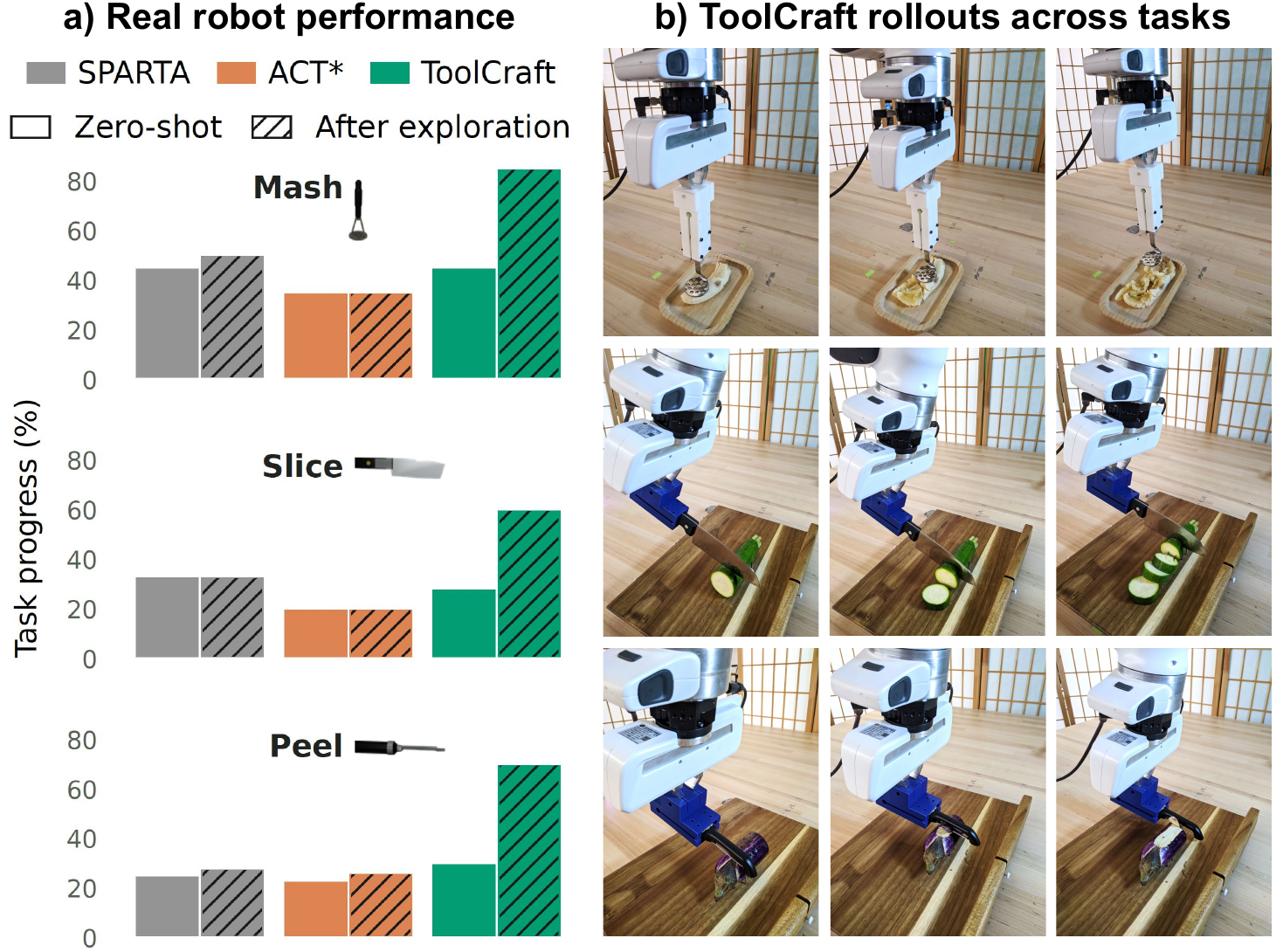}
    \caption{
    \method successfully distills and augments tool-use skills from human videos to drive efficient exploration on a real robot, while the baselines fail to  improve.
    }
    \label{fig:real_robot}
    \vspace{-1em}
\end{figure}

\vspace{2mm}
\custompar{Q4) Can \method recover real-world tool skills from human videos?}
We finally evaluate \method on a real Franka Panda using primitives recovered directly from human videos. Unlike simulation, these demonstrations are not clean robot trajectories: wrist-pose estimation, camera calibration, depth reconstruction, and human--robot embodiment mismatch introduce substantial error.
We therefore evaluate whether the learned augmented primitive manifold can refine these imperfect motion priors into successful tool--object interactions.
Zero-shot execution provides a useful initialization but is insufficient for reliable completion, particularly for the more contact-sensitive slicing and peeling tasks. With only \stat{10} exploration trials on average, however, \method identifies effective primitives and achieves high success rates across the source objects (Fig.~\ref{fig:real_robot}). Once identified, the refined primitive is reused throughout the remaining long-horizon task, requiring no further demonstrations or policy updates. These results show that \method need not recover a perfect robot trajectory from video: human motion provides the skill prior, while structured latent exploration closes the remaining embodiment and contact gap with only a small amount of physical interaction.
\section{Lessons and Conclusion}
\label{sec:conclusion}

This work studies repeated, contact-rich tool use through a structured action representation. \method factorizes tool use into \textit{where} to act and \textit{how} to interact, yielding a reusable primitive skill space that supports spatial generalization, transfer across tool geometries, and efficient exploration on new objects.
Our results also highlight several open challenges. 
First, \benchmark models task-relevant material behavior rather than full continuum mechanics; richer deformable simulation and calibration from real interaction data could improve physical fidelity. 
Second, we factor out object stabilization using fixtures, whereas many real tool-use tasks require coordinated bimanual manipulation. 
Third, primitives recovered from human videos inherit pose-estimation, calibration, and embodiment errors and do not reveal interaction forces, motivating improved motion recovery and integration of force or tactile feedback. 
Finally, the learned skill space remains bounded by the diversity of demonstrated motions, suggesting future work on continually expanding the repertoire across broader tools, objects, and tasks.
Overall, our findings suggest that structured factorization and skill discovery together provide a compact, reusable representation for repeated state-changing tool use.

%%%%%%%%%%%%%%%%%%%%%%%%%%%%%%%%%%%%%%%%%%%%%%%%%%%%%%%%%%%%%%%%%%%%%%%%%%%%%%%%

% Appendixes should appear before the acknowledgment.

% \bibliographystyle{plain}
% \bibliography{root}
\printbibliography

\end{document}